\pdfoutput=1
\documentclass[10pt,twocolumn,letterpaper]{article}
\usepackage[pagenumbers]{cvpr}
\usepackage{microtype}
\usepackage{multirow}
\usepackage{stfloats}
\definecolor{linkblue}{RGB}{12,100,119}
\usepackage[breaklinks,colorlinks,allcolors=linkblue]{hyperref}
\hypersetup{pdftitle={Soccer4D: Monocular Match Reconstruction via Specialist Perception and Vision-Language Reasoning},
            pdfauthor={Yudian Wang, Renzhi Tian, Kaiwen Duan, Jiacheng Shao, Xinyue Huo, Pengfei Chen, Jiannan Ge, Yunning Cao, Sida He, Lingxi Xie, Honggang Qi, Qi Tian}}
\graphicspath{{figures/}}
\newcommand{\vect}[1]{\mathbf{#1}}
\newcommand{\norm}[1]{\left\lVert#1\right\rVert}
\newcommand{\fitg}{Fit-$g$}

\newcommand{\R}{\mathbb{R}}
\newcommand{\figref}[1]{Fig.~\ref{#1}}
\newcommand{\tabref}[1]{Tab.~\ref{#1}}

\newcommand{\secref}[1]{Sec.~\ref{#1}}
\title{Soccer4D: Monocular Match Reconstruction\\
via Specialist Perception and Vision-Language Reasoning}
\author{%
Yudian Wang$^{2,*}$, Renzhi Tian$^{2,*}$, Kaiwen Duan$^{1,\dagger}$, Jiacheng Shao$^{1}$, Xinyue Huo$^{1}$, Pengfei Chen$^{1}$,\\
Jiannan Ge$^{1}$, Yunning Cao$^{1}$, Sida He$^{1}$, Lingxi Xie$^{1}$, Honggang Qi$^{2}$, Qi Tian$^{1}$\\[4pt]
{\normalsize $^{1}$\,Huawei Technologies Ltd \qquad $^{2}$\,University of Chinese Academy of Sciences}\\[3pt]
{\tt\small \{wangyudian26, tianrenzhi25\}@mails.ucas.ac.cn, hgqi@ucas.ac.cn,}\\
{\tt\small \{huoxinyue2, chenpengfei64, gejiannan2, hesida1, tian.qi1\}@huawei.com,}\\
{\tt\small kaiwenduan@outlook.com, shaojiacheng2@h-partners.com, \{ytcaoyunning, 198808xc\}@gmail.com}%
}

\begin{document}
\twocolumn[{%
  \renewcommand\twocolumn[1][]{#1}%
  \maketitle
  \captionsetup{type=figure}
  \centering
  \includegraphics[width=\textwidth]{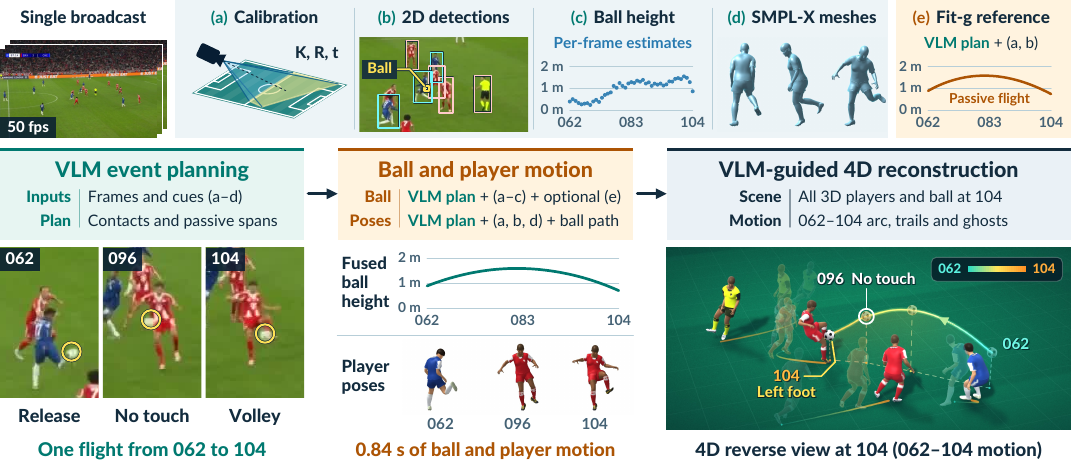}
  \caption{\textbf{Soccer4D on a broadcast pass (062--104).}
  \textbf{Top:} From 50\,fps video, we estimate (a)~camera calibration, (b)~2D detections, (c)~ball heights, and (d)~SMPL-X meshes. Planned passive spans yield (e)~\fitg{} references.
  \textbf{Bottom left:} Using frames and cues (a)--(d), the VLM infers one flight from release (062) to a left-footed volley (104) despite the overlap at 096 (\emph{No touch}).
  \textbf{Bottom middle:} Initial fused ball height and VLM-refined poses in the broadcast view.
  \textbf{Bottom right:} Refined ball path and player motion (062--104) in the reverse view.}
  \label{fig:teaser}
  \par\medskip
}]
{\renewcommand\thefootnote{}\begin{NoHyper}\footnotetext{$^{*}$\,Equal contribution. \quad $^{\dagger}$\,Project leader.}\end{NoHyper}}
\begin{abstract}
We present Soccer4D, a system for 4D reconstruction of soccer matches from a single broadcast view.
It recovers the ball's 3D trajectory and each player's position and body pose throughout a play.
A reconstruction that closely matches the broadcast can reveal large errors in depth and pose from another angle.
Distant players occupy few pixels, making their orientation and limb movements difficult to estimate.
Even a small error in ball height can shift the reconstructed trajectory by several meters on the pitch.
We calibrate the camera using pitch markings.
Our perception module tracks players and the ball, estimates 3D body poses, and predicts ball height.
We also fit physical models to the ball's 2D track during free flight and rolling.
Each fit provides a local estimate of the ball's 3D trajectory.
A vision-language model (VLM) identifies these intervals of passive motion by detecting when a player touches the ball or the ball bounces.
The VLM then integrates the visual observations and physics-based trajectory estimates with its understanding of the play to assess their reliability and infer interactions between players and the ball.
These judgments guide the reconstruction of the ball's 3D trajectory and each player's position and pose in a common coordinate system on the pitch.
Finally, the VLM compares renderings of the reconstructed play with the original broadcast.
The discrepancies it identifies guide joint refinement of the ball trajectory and player poses for synchronized replay from new viewpoints.
Project page: \url{https://soccer4d.github.io/}.
\end{abstract}

\section{Introduction}
\label{sec:intro}

We study how to reconstruct a soccer play in 4D from a single broadcast camera, accurately recovering the ball's 3D trajectory and each player's position and body pose over time. Representing these motions in a common pitch coordinate system synchronized with the video lets viewers watch from any viewpoint. In \figref{fig:teaser}, a virtual camera across the field shows the players' movements alongside the ball's trajectory.

A typical reconstruction starts with the pitch as a fixed spatial reference~\cite{liu2006extracting,rematas2018soccer}, calibrating the camera against field markings to relate image measurements to field coordinates~\cite{theiner2023tvcalib,gutierrez2026pnlcalib}. Tracking establishes each player's path across the field~\cite{somers2024gsr}, while 3D pose estimation captures body motion along it~\cite{jiang2024worldpose,khan2026field}. The ball's 3D trajectory is recovered from its image track by predicting height over time~\cite{ponglertnapakorn2025where} or fitting a physical motion model~\cite{grad2026physics}.

In practice, however, broadcast footage challenges every step. Even in standard views, field-marking calibration is often ill-conditioned or fails verification, while close-ups leave too few markings to calibrate at all. In wide shots, players span only a few dozen pixels, obscuring body orientation and limb motion. For the ball, a 2D track leaves its height ambiguous, and single-view height predictions remain noisy. At shallow viewing angles, a small height error can shift the 3D trajectory by several meters. Fitting a physical model instead requires knowing when the ball flies freely, rolls, or is controlled, yet occlusions often hide these transitions.

To address these challenges, we introduce \textbf{Soccer4D}, a monocular 4D reconstruction system comprising five core modules: camera calibration, visual perception, physics-based ball trajectory estimation, kinematic player reconstruction, and vision-language reasoning (\figref{fig:teaser}). The calibration module filters invalid per-frame estimates, refines parameters against visible pitch markings, and tracks background features across short gaps. The perception module uses a shared network to detect players and the ball, regress 3D SMPL-X meshes~\cite{pavlakos2019smplx}, and predict ball height, then tracks players and refines ball centers into a 2D trajectory.

Next, a physics-based ball solver and a kinematic player solver reconstruct 3D motion on the pitch. Given passive intervals---free flight or rolling---the ball solver fits local physical trajectories and optimizes a full-shot 3D path combining these fits with the 2D track, predicted heights, and bounce or touch heights. For players, the kinematic solver maps predicted 3D poses to field coordinates, filters brief glitches, and smooths joint rotations. From each pose, it sets pelvis height so the feet rest on the pitch, places the player along the pelvis ray at that height, and aligns the striking leg with reliable 3D ball positions at known touches. Neither solver, however, knows on its own when passive motion starts or stops or which player touches the ball.

To infer passive spans and player--ball interactions, the final module applies a pretrained vision-language model (VLM) to the calibration and perception outputs. For each time window, we give the VLM visual and numerical summaries pairing broadcast views with projected SMPL-X skeletons, ball motion and height plots, and frame-indexed measurements. Using its knowledge of soccer over time, the VLM separates passive flights and rolls from bounces and touches. Around an occlusion, for example, it compares a nearby player's actions with the ball's motion and height before and after the gap to judge whether a flight continues or a touch occurred, along with the striking limb and coarse contact height. It also identifies team kit palettes.

The VLM compiles these judgments into a shared \emph{event plan} that coordinates both solvers to build an initial 4D scene: it reviews flagged local fits before global ball optimization, then passes depth-verified ball positions and planned touches to the player solver. Because single-pass planning can leave errors in pose, depth order, missed balls, or player identity, the VLM iteratively compares original-camera renders of this scene against the broadcast video. From these comparisons, it marks visible 2D joints and ball centers, along with contacts, occlusion order, and identity or kit fixes. A joint optimizer then refines each player's 3D joint rotations and position alongside the 3D ball path to match the video under silhouette and physics constraints. Finally, skinning the shared SMPL-X template with the refined rotations and reviewed kit textures unites the players, pitch, and 3D ball into a synchronized 4D scene for free-viewpoint replay.

\section{Related Work}
\label{sec:related}

\paragraph{Reconstructing a game.}
Early monocular work tracked players on the pitch plane and recovered 3D ball paths along a vertical flight plane~\cite{liu2006extracting}. Rematas et al.~\cite{rematas2018soccer} learned player depth maps from soccer video games for free-viewpoint replays, without articulated meshes or 3D ball trajectories. SoccerNet-v3~\cite{cioppa2022soccernetv3} enabled multi-view spatial localization across broadcasts, and SoccerNet Game State Reconstruction~\cite{somers2024gsr} unified player tracking and identification on a 2D tactical minimap. Beyond a minimap, an articulated 4D replay reveals full-body posture and which leg could have reached a pass. Recent datasets use synchronized stadium cameras~\cite{jiang2024worldpose} or broadcast replays~\cite{gutierrez2025soccernetv3d} for 3D supervision, whereas we jointly reconstruct calibrated 3D ball paths and clothed SMPL-X players~\cite{pavlakos2019smplx} from a single continuous view.

\paragraph{Placing players on the field.}
Registering frames to a pitch template constrains camera pose and focal length, evolving from synthetic retrieval~\cite{chen2019sports} and keypoint-line registration~\cite{nie2021robust,chu2022sports} to differentiable line alignment in TVCalib~\cite{theiner2023tvcalib} and point-and-line optimization in PnLCalib~\cite{gutierrez2026pnlcalib}, while SoccerMaster~\cite{yang2026soccermaster} shares soccer representations across perception tasks. We mitigate ill-conditioned broadcast estimates via reprojection screening, pitch-line refinement, and optical-flow gap bridging. For human bodies, single-image regressors~\cite{kanazawa2018hmr,pavlakos2019smplx,goel2023humans} recover camera-relative meshes, and CLIFF~\cite{li2022cliff} uses full-frame box location to resolve global orientation. World-grounded video methods pair motion priors with SLAM or foot contacts~\cite{rempe2021humor,ye2023slahmr,shin2024wham,wang2024tram}, while Field Converter~\cite{khan2026field} learns temporal corrections to geometric pitch placements. Because telephoto zooms challenge generic SLAM, we smooth SMPL-X rotations on $\mathrm{SO}(3)$, ground each player via pelvis-ray intersection at the articulation-derived height, and refine joints at contacts.

\paragraph{Following the ball.}
Multi-camera rigs triangulate independent sight lines for real-time 3D tracking~\cite{ren2008realtime}, whereas broadcasts provide one moving view. Monocular diameter cues~\cite{vanzandycke2022ball,calandre2021extraction} fail in wide shots where the ball spans few pixels. Neural trackers predict height from 2D tracks~\cite{ponglertnapakorn2025where} or switch discrete modes~\cite{vorobev2026realtime}, yet remain noisy at shallow viewing angles. Physical models regularize flight between contacts: Maksai et al.~\cite{maksai2016players} built physically constrained interaction graphs for multi-view tracking, and Grad et al.~\cite{grad2026physics} benchmarked monocular models including \fitg{} from annotated intervals. We adopt \fitg{} as soft local references, infer intervals from video, review conflicting fits, and fuse surviving references with 2D tracks and heights in one global solve.

\paragraph{Contacts.}
Contacts break monocular scale ambiguity across sports: TT3D~\cite{gossard2025tt3d} exploits table-bounce physics and spin in table tennis, and Volley3D~\cite{boussouf2026volley3d} anchors volleyball trajectories to reconstructed hand vertices. In wide soccer broadcasts, however, a distant player's reconstructed foot can itself be misplaced by over a meter. Hamzeh~\cite{hamzehcontact} classifies contacts visually to interpolate 2D field paths. We instead constrain the ball using a coarse contact height along its viewing ray and pass the 3D ball back to refine the striking leg after checking visibility and depth.

\paragraph{Visual reasoning and simulation.}
Visual Programming~\cite{gupta2023visualprogramming} and ViperGPT~\cite{suris2023vipergpt} delegate perception subtasks from language models to modular routines, while Set-of-Mark~\cite{yang2023setofmark} uses indexed visual markers to ground spatial references. In physical and sports video understanding, prior work couples language to differentiable dynamics~\cite{ding2021dynamic}, builds executable worlds for video question answering~\cite{yang2026physmind}, or aligns soccer footage with match commentary~\cite{rao2024matchtime}. Rather than producing text alone, our VLM reasons over visual sheets and frame-indexed summaries to emit a structured event plan that sets, audits, and updates the constraints of deterministic 4D reconstruction solvers.

\section{Method}
\label{sec:method}

We take a continuous monocular broadcast shot of $N$ frames at known frame rate $f$. We assume a flat $105\!\times\!68$\,m pitch with the world origin at midfield, $x$ along the touchline, and $z$ pointing up, observed by a camera that is static or pans, tilts, and zooms on a tripod. For each frame $t$, Soccer4D recovers a calibrated camera $\pi_t$, a 3D ball center $\vect X_t=(x_t,y_t,z_t)^\top$, and articulated 3D SMPL-X~\cite{pavlakos2019smplx} player bodies placed on the pitch. Following the five-module architecture in \secref{sec:intro}, we detail camera calibration (\secref{sec:calib}), our unified visual perception network (\secref{sec:perception}), physics-based ball trajectory estimation (\secref{sec:ball}), kinematic player reconstruction (\secref{sec:players}), and vision-language event reasoning with closed-loop refinement (\secref{sec:vlm}).

\subsection{Camera Calibration}
\label{sec:calib}

As the camera follows a long pass, the ball can travel tens of meters while barely moving in the image. Pitch calibration decouples camera from player and ball motion, yielding metric viewing rays. PnLCalib~\cite{gutierrez2026pnlcalib} initializes per-frame intrinsics and pose from keypoint and line heatmaps. Valid fits require well-conditioned intrinsics, a plausible positive-depth pose, $\ge 6$ keypoints and $6$ line endpoints (or $\ge 8$ keypoints with $\ge 3\%$ image convex hull), and $1920$\,px-normalized errors $\le 6$\,px median (keypoints) and $\le 15$\,px 90th-percentile (keypoints, endpoint-to-line). On failure, we refit without line refinement, lower heatmap thresholds (lines, then both) if needed, and leave unresolved frames as gaps.

With a fixed tripod, we pool valid frames into a shared camera center and align to turf lines via orientation-matched distance maps---first painted masks, then thinned centerlines to remove width ambiguity. Static shots fit one camera on a temporal median image, keeping radial distortion only if held-out alignment improves; moving views mask players to refine rotation and focal length about this center. Robust cubic splines smooth both and fill short gaps; forward--backward optical flow on background features bridges longer gaps, correcting drift at the next calibrated frame.

\begin{figure*}[t]
 \centering
 \includegraphics[width=\textwidth]{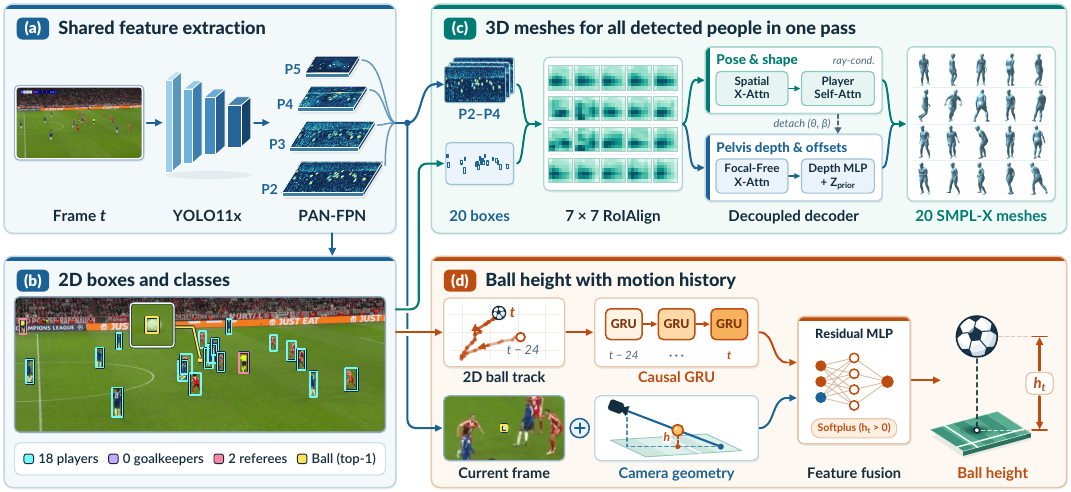}
 \caption{\textbf{Unified visual perception network.} (a,b) We show all person detections and the top-scoring ball box. (c) RoIAlign samples shared full-frame features at the 20 person boxes. One pass predicts meshes for all 18 players and both referees. Their poses appear on a common SMPL-X template in the same order as the feature grids. (d) A causal GRU encodes ball appearance, 2D position, and velocity over up to 25 frames ending at $t$. The height head combines this history with current visual and geometric cues.}
 \label{fig:perception}
\end{figure*}

\subsection{Unified Visual Perception Network}
\label{sec:perception}

Broadcast footage contains both tiny 6--12\,px balls and distant players spanning only a few dozen pixels. We unify 4-class detection, 3D SMPL-X mesh regression, and causal ball height prediction on one shared feature pyramid (\figref{fig:perception}).

\paragraph{Shared pyramid and 4-class detection.}
We extend YOLO11x~\cite{jocher2024yolo11} and its PAN-FPN neck with a stride-4 \texttt{P2} level (\texttt{P2}--\texttt{P5}), doubling resolution for tiny balls and distant people while preserving pretrained backbone weights. Multi-scale heads detect \emph{ball}, \emph{player}, \emph{goalkeeper}, and \emph{referee} with class-weighted classification, CIoU, and DFL losses, augmented with a Normalized Wasserstein Distance (NWD)~\cite{wang2021nwd} auxiliary loss ($C=12$\,px) on foreground ball anchors to counter vanishing IoU gradients.

\paragraph{HMR-based 3D SMPL-X mesh head.}
Following Human Mesh Recovery (HMR)~\cite{kanazawa2018hmr,goel2023humans}, we regress SMPL-X~\cite{pavlakos2019smplx} residuals around the SMPL mean (22 continuous 6D rotations~\cite{zhou2019rotation} for axial twist, 10 shape $\beta$, and pelvis translation) via a frozen differentiable pelvis-centered SMPL-X layer. Unlike crop-based HMR, $7\!\times\!7$ RoIAlign ($1.10\times$ expansion) on \texttt{P2}--\texttt{P4} recovers all detected people in one pass (\figref{fig:perception}c). Under broadcast zoom, regressing depth from camera intrinsics overfits to training focal lengths, yielding oversized or shrunken meshes when zoom changes or is approximate; we thus decouple the HMR decoder. A \emph{pose and shape branch} fuses RoI features, \texttt{P5} context, box geometry, mean parameters, and CLIFF-style~\cite{li2022cliff} camera rays (for global orientation) via spatial cross-attention and inter-player self-attention. A \emph{focal-invariant depth branch} factors focal length $f_y$ out analytically via a pinhole prior $Z_{\rm prior}=\mathrm{clip}(f_y H_{\rm ref}/b_h,1.5,250)$ ($H_{\rm ref}=1.70$\,m) from the undistorted box $(u_c,v_c,b_w,b_h)$ and predicts bounded residuals $Z_{\rm pelvis}=Z_{\rm prior}\exp(\delta)$, $(u_p,v_p)=(u_c+\Delta u\,b_w,\,v_c+\Delta v\,b_h)$ ($|\delta|\le 1$, $|\Delta u|,|\Delta v|\le 0.5$ via $\tanh$). Because $f_y$ enters linearly via $Z_{\rm prior}$, it cancels on reprojection, matching projected mesh scale to the 2D box at any zoom. Excluding intrinsics and rays, it uses focal-free cross-attention and \emph{detached} body pose and shape so posture (e.g., crouching) refines depth without leaking focal cues. Following HMR, we train with 3D joint, vertex, rotation, shape, pelvis, log-depth, and box-normalized 2D reprojection losses.

\paragraph{Causal ball height head.}
With the detector and mesh head frozen, a causal height head attaches to the FPN (\figref{fig:perception}d). For the top-scoring ball box, it fuses multi-scale FPN features, local pixel crops (scale and turf shadows), ray geometry (ground intercept, slope, expected ground ball size), and a 25-frame causal GRU over tracked appearance, 2D position, and velocity. A softplus residual MLP predicts $h_t>0$ around a $0.2$\,m prior (3-seed mean), trained with $\mathcal{L}_{\rm 3D}=\norm{\vect B_t(h_t)-\vect X_t^{\rm gt}}_2$ (\secref{sec:ball}) to weight shallow rays heavily.

\paragraph{Tracking and subpixel ball refinement.}
We track players via gated Hungarian matching of pitch-projected box bottoms. To prevent meter-scale errors from quantized or blurred ball boxes at shallow angles, we refine each ball center to subpixel precision as a bright-component centroid after median background or local turf suppression, falling back under low SNR or ambiguous player overlap.

\subsection{Physics-Based Ball Trajectory Estimation}
\label{sec:ball}

Given camera center $\vect C_t$ and undistorted ray $\vect d_t$ through ball pixel $\vect u_t$, height $h$ fixes a unique 3D point $\vect B_t(h)=\vect C_t+(h-C_{t,z})\,\vect d_t/d_{t,z}$. At shallow broadcast angles, small height errors shift pitch position by meters, and free-flight physics alone remains scale-ambiguous until anchored by a contact height such as a bounce ($r=0.11$\,m) or touch. On VLM-planned passive spans (\secref{sec:vlm}), we filter 2D outliers and fit \fitg{} flight and ground-roll models~\cite{grad2026physics} as local references, retrying failed or high-error flights with fixed gravity and drag, adding soft fallbacks for short rapid bounces and rejected contact-bounded flights, and auditing fit diagnostics via VLM review before global fusion.

\begin{figure}[t]
 \centering
 \includegraphics[width=\columnwidth]{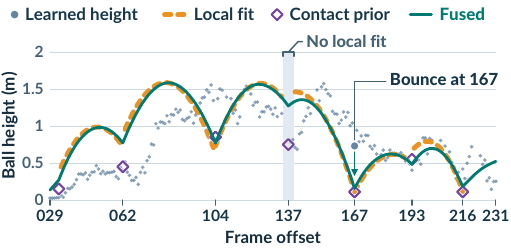}
 \caption{\textbf{Height of the fused 3D ball trajectory.}
 The global solution (teal) bridges frames 135--139, where no local fit is available.
 At the bounce in frame 167, the learned height is $0.73$\,m. The local fit and the ground contact prior both favor $0.11$\,m, and the fused height is $0.16$\,m.}
 \label{fig:events}
\end{figure}

\label{sec:fusion}
We fuse local references across contacts, active play, and occlusions into an initial 3D ball trajectory $\vect X_{1:N}$ ($z_t\ge r$) via sparse trust-region least squares (\figref{fig:events}) with four soft terms: (i)~2D reprojection, learned heights $h_t$, and VLM missed-ball anchors; (ii)~local fits weighted by reprojection error, VLM weight $\tau$, and gravity consistency with $9.81$\,m/s$^2$; (iii)~event heights (tight at bounces/rolls, softer at touches); and (iv)~piecewise smoothness toward flight gravity or zero acceleration, relaxed at contacts and segment boundaries and broken across camera jumps. Comparing against a physics-free solve flags frames diverging by $\ge 3$\,m alongside rejected fits, height conflicts, and fallback interiors, passing only visible, unflagged positions to initial player IK (\secref{sec:players}) before joint visual refinement (\secref{sec:vlm}).

\subsection{Kinematic Player Reconstruction and Template Rendering}
\label{sec:players}

\paragraph{Stabilizing the pose.}
To prevent camera pans from rotating stationary players, we map predicted SMPL-X root orientations $R_c$ (\secref{sec:perception}) to pitch coordinates via $R_w=R_{\rm cam}^{\top}R_c$.
For each joint, we reject brief orientation spikes (preserving sustained dives and slides), slerp across gaps, and smooth on $\mathrm{SO}(3)$, falling back to speed-driven gaits only when a track lacks usable meshes.

\paragraph{Placing the player on the pitch.}
A fixed pelvis height would make crouching players slide across the pitch.
Applying the smoothed rotations to a shared neutral SMPL-X skeleton gives per-frame foot offsets via forward kinematics; grounding the lower sole---or keeping body clearance during dives and slides---fixes $z_{\rm pelvis}(t)$.
Intersecting the pelvis pixel ray $(u_p,v_p)$ with $z=z_{\rm pelvis}(t)$ and smoothing $(x,y)$ per continuous camera segment places each player on the field.

\paragraph{Initial pose refinement.}
Before visual review, we apply bounded local rotations only on VLM-flagged spans (\secref{sec:vlm}), scaled by $1-\eta$ ($\eta\in[0,1]$).
At confirmed strikes with depth-verified balls (\secref{sec:ball}), leg IK adjusts only the striking leg while fixing the pelvis and support leg and checking foot clearance.
Independently, flagged torso, facing, or arm errors trigger smoothly tapered spine and arm adjustments without moving hips or feet; these initial poses are then jointly refined with the ball during visual review (\secref{sec:vlm}).

\paragraph{Rendering the replay.}
The refined rotations animate the shared SMPL-X mesh, preserving limb twist, with kits chosen from role, median shirt color, and reviewed links or kit overrides.
We fuse foreground-masked frames via temporal median into a clean grass mosaic, fill unseen areas synthetically, and draw markings and goals geometrically; original-camera WebGL renders feed visual review (\secref{sec:vlm}) and synchronized free-viewpoint replay.

\subsection{VLM Reasoning and Closed-Loop Event \mbox{Planning}}
\label{sec:vlm}
\label{sec:plan}

\begin{figure*}[t]
 \centering
 \includegraphics[width=\textwidth]{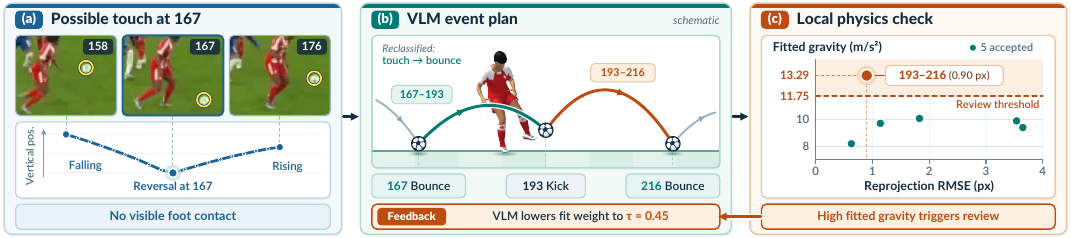}
 \caption{\textbf{VLM event planning with physics feedback.}
 (a) Vertical motion reverses at 167 clear of the foot.
 (b) The VLM reclassifies 167 as a bounce before the 193 kick (schematic).
 (c) Only 193--216 (\figref{fig:events}) triggers review ($0.90$\,px RMSE, $g=13.29$\,m/s$^2$), setting $\tau=0.45$.}
 \label{fig:vlm_loop}
\end{figure*}

The deterministic solvers in \secref{sec:ball} and \secref{sec:players} rely on discrete match semantics---phase transitions, contacts, and pose conflicts---that geometric heuristics often misclassify under shallow broadcast angles, occlusions, and 2D ball--player overlaps.
Rather than regressing 3D coordinates, we use a pretrained VLM as a \emph{semantic planner and closed-loop auditor} that compiles a schema-validated \emph{event plan} shared by both solvers: it provides passive spans, contact cues, and fit revisions for ball estimation (\secref{sec:ball}), plus striking limbs, mesh trust $\eta$, and kit palettes for players (\secref{sec:players}).

\paragraph{Multimodal window inputs.}
We process shots in ${\sim}4.5$\,s windows ($1$\,s overlap), pairing four visual sheets---wide views, interaction close-ups, $(u_t,v_t)$ and $h_t$ curves, and player crops with projected SMPL-X skeletons---with a frame-indexed brief of camera motion, player--ball distances, proposals, and gaps.

\paragraph{Event plan inference and merging.}
Conditioned on these cues, the VLM verifies visible contact and a sustained velocity or height kink before accepting a touch: it rejects silhouette crossings (e.g., frame 096 in \figref{fig:teaser}), reclassifies sharp vertical reversals with smooth horizontal motion clear of players as bounces (\figref{fig:vlm_loop}a--b), and requires ground-contact evidence (e.g., an attached shadow) for rolls while marking height conflicts as uncertain.
It also marks occlusions to bridge, offscreen arcs to drop, and centers with coarse heights for visible missed balls; for confirmed touches, it estimates contact height from body landmarks and names the striking player and limb, while rating pose errors, mesh trust $\eta$, and kit palettes from the skeleton sheets.
Across windows, we deduplicate events (preferring interior detections), merge compatible spans, and split intervals at touches and bounces so \fitg{} runs only on qualifying passive flights and rolls ($\ge 0.36$\,s and $8$ frames), keeping rapid bounces as priors.

\begin{table*}[b]
\centering
\footnotesize
\setlength{\tabcolsep}{4pt}
\begin{tabular*}{\textwidth}{@{\extracolsep{\fill}}lllll@{}}
\toprule
Dataset & Views / Source & Split (Train / Val / Test) & Native Labels & Training Role \\
\midrule
SoccerNet-v3~\cite{cioppa2022soccernetv3} & Broadcast (400 matches) & 24,459 / 4,797 / 4,730 & Pitch lines, 2D boxes/roles & Stage 1 (2D det) \\
WorldPose~\cite{jiang2024worldpose} & Broadcast (89 clips) & 125,280 / 13,959 / 13,141 & Calib., 3D SMPL-X & Stage 1 (2D det + 3D mesh) \\
ISSIA-Soccer~\cite{dorazio2009issia,gutierrez2025soccernetv3d} & 6 fixed 25\,fps cams & 7,807 / 2,602 / 5,202$^\dagger$ & Calib., 2D boxes, 3D ball & Stage 1 (det), Stage 2 (ISSIA) \\
Dual-View Broadcast (ours) & Broadcast + tactical & 626k / 158k / 146k$^\ddagger$ & Calib., 3D ball & Stage 2 (broadcast height) \\
\bottomrule
\end{tabular*}
\caption{\textbf{Training datasets for the unified visual perception network.}
All four datasets receive harmonized 4-class 2D labels via our 3-step pipeline.
$^\dagger$Camera-disjoint split (\texttt{cam3,4,6} / \texttt{cam5} / \texttt{cam1,2}), giving 2,097 / 312 / 761 25-frame 3D ball windows.
$^\ddagger$In-house 7-match split (5 / 1 / 1; 860 sequences; 930k $1920\!\times\!1080$ frames), giving 45,461 / 8,274 / 3,708 valid 25-frame 3D ball windows.}
\label{tab:perception_datasets}
\end{table*}

\paragraph{Closed-loop physics verification.}
Because single-pass reasoning can still misplace transitions or conflict with 3D ballistics, we audit every local \fitg{} fit before global fusion, flagging spans that fail, exceed $8$\,px reprojection RMSE, yield gravity outside $(6.45,11.75)$\,m/s$^2$, or keep reliable heights $\ge 0.9$\,m for at least $0.32$\,s during a roll.
The VLM reviews flagged intervals once with their diagnostics and crops, and may shift a boundary by up to three frames, relax a disputed roll, or downweight an accepted fit via $\tau$ (e.g., $\tau=0.45$ on 193--216 in \figref{fig:vlm_loop}c, where $g=13.29$\,m/s$^2$ despite $0.90$\,px RMSE).
Revised spans are refitted for global ball optimization (\secref{sec:ball}), and only visible, depth-verified ball positions guide leg IK (\secref{sec:players}).

\section{Experiments}
\label{sec:experiments}

\subsection{Perception Data, Training, and Inference Setup}
\label{sec:exp_perception_setup}

\paragraph{Training datasets.}
We combine SoccerNet-v3~\cite{cioppa2022soccernetv3}, WorldPose~\cite{jiang2024worldpose}, ISSIA-Soccer/3D~\cite{dorazio2009issia,gutierrez2025soccernetv3d}, and our \textbf{Dual-View Broadcast} dataset to supervise 4-class boxes, 3D SMPL-X meshes, and 3D ball heights (\tabref{tab:perception_datasets}).
Dual-View Broadcast pairs broadcast and synchronized tactical views across seven matches, calibrated with PnLCalib~\cite{gutierrez2026pnlcalib} and triangulated~\cite{gutierrez2025soccernetv3d} for 3D ball-height labels.

\paragraph{Unified 2D label harmonization.}
To harmonize partial 4-class annotations for training, we run three steps across all datasets:
\textbf{(1)}~YOLO11x~\cite{jocher2024yolo11} detects on-pitch people (aligned 1-to-1 with WorldPose SMPL-X boxes);
\textbf{(2)}~the SoccerNet-v3D detector~\cite{gutierrez2025soccernetv3d} labels 2D balls; and
\textbf{(3)}~SoccerMaster~\cite{yang2026soccermaster} assigns \emph{player}, \emph{goalkeeper}, or \emph{referee} roles to Step-1 boxes.
All 2D evaluations use original benchmark annotations.

\paragraph{Two-stage training.}
We train on $736\!\times\!1280$ inputs in two stages so height learning never degrades detection or meshes.
\emph{Stage~1} initializes \texttt{P2}--\texttt{P5} YOLO11x from COCO weights with the mesh head and trains 40 epochs (8 GPUs, batch 128, AdamW) on single-dataset batches of WorldPose, SoccerNet-v3, and ISSIA ($50/35/15\%$): 2D-only batches bypass the mesh head, while WorldPose updates all branches with geometry-preserving augmentations.
\emph{Stage~2} freezes Stage~1 and trains the causal height head with $\mathcal{L}_{\rm 3D}$ on Dual-View Broadcast (and separately on ISSIA), merging 3 seeds.

\paragraph{Inference thresholds.}
At inference ($736\!\times\!1280$), class-wise NMS ($\mathrm{IoU}{=}0.50$, max 100) filters duplicates; people ($\text{conf}\ge 0.25$) enter the mesh head jointly, while \emph{ball} uses $\text{conf}\ge 0.10$ for recall, leaving false positives to tracking and VLM reasoning (\secref{sec:vlm}).
The height head tracks top-3 ball candidates ($\ge 0.02$) for GRU continuity, emits heights at $\ge 0.10$, and lifts $h_t$ to 3D only under valid calibration with $h_t\ge 0$, $|d_{t,z}|\ge 0.01$, and positive depth.

\subsection{Quantitative Comparisons}
\label{sec:exp_comparisons}

\begin{table*}[t]
\centering
\footnotesize
\setlength{\tabcolsep}{2.6pt}
\begin{tabular*}{\textwidth}{@{\extracolsep{\fill}}lrcccccrrrrrr@{}}
\toprule
 & & \multicolumn{2}{c}{2D Ball ($\text{AP}_{50}/\text{AR}_{50}@3$)} & \multicolumn{3}{c}{2D Person ($\text{AP}_{50}/\text{AR}_{50}@100$)} & \multicolumn{6}{c}{Player Role ($\text{AP}_{50}$)} \\
\cmidrule(lr){3-4}\cmidrule(lr){5-7}\cmidrule(lr){8-13}
 & & \multirow{2}{*}{SNv3D~\cite{gutierrez2025soccernetv3d}} & \multirow{2}{*}{GSR~\cite{somers2024gsr}} & \multirow{2}{*}{SNv3~\cite{cioppa2022soccernetv3}} & \multirow{2}{*}{WorldPose~\cite{jiang2024worldpose}} & \multirow{2}{*}{GSR~\cite{somers2024gsr}} & \multicolumn{3}{c}{SNv3~\cite{cioppa2022soccernetv3}} & \multicolumn{3}{c}{GSR~\cite{somers2024gsr}} \\
\cmidrule(lr){8-10}\cmidrule(lr){11-13}
Method & FPS & & & & & & \multicolumn{1}{c}{Pl.} & \multicolumn{1}{c}{GK} & \multicolumn{1}{c}{Ref.} & \multicolumn{1}{c}{Pl.} & \multicolumn{1}{c}{GK} & \multicolumn{1}{c}{Ref.} \\
\midrule
\multicolumn{13}{l}{\emph{Zero-shot generic detectors (COCO)}} \\
YOLOv8x~\cite{jocher2023yolov8} & 83.8 & 22.2/44.7 & 29.2/48.4 & 87.6/94.7 & 94.1/97.6 & 89.3/93.9 & -- & -- & -- & -- & -- & -- \\
YOLO11x~\cite{jocher2024yolo11} & 82.8 & 17.5/42.5 & 31.0/49.3 & 86.7/94.9 & 93.8/97.8 & 89.8/\underline{94.4} & -- & -- & -- & -- & -- & -- \\
YOLO26x~\cite{jocher2026yolo26} & 89.6 & 34.8/53.4 & 35.1/52.7 & 86.0/94.9 & \underline{94.3}/\underline{97.9} & 90.3/\textbf{94.5} & -- & -- & -- & -- & -- & -- \\
RT-DETR-X~\cite{zhao2024detrs} & 178.4 & 31.2/45.1 & 22.7/40.7 & \underline{87.8}/\textbf{96.0} & 92.0/96.5 & 87.5/92.4 & -- & -- & -- & -- & -- & -- \\
\midrule
\multicolumn{13}{l}{\emph{Soccer-specialized baselines}} \\
YOLO-SN-Ball~\cite{gutierrez2025soccernetv3d} & 119.2 & 59.2/70.5 & \underline{36.5}/53.6 & -- & -- & -- & -- & -- & -- & -- & -- & -- \\
YOLO-SN-Ball-Opt~\cite{gutierrez2025soccernetv3d} & 116.9 & \textbf{83.7}/\textbf{90.9} & \textbf{38.8}/\underline{56.2} & -- & -- & -- & -- & -- & -- & -- & -- & -- \\
SoccerMaster~\cite{yang2026soccermaster} & 36.2 & -- & -- & 78.9/87.2 & 93.5/97.8 & \textbf{92.2}/94.2 & \underline{79.2} & \underline{46.8} & \underline{73.5} & \textbf{94.0} & \textbf{84.6} & \textbf{89.5} \\
\midrule
\multicolumn{13}{l}{\emph{Unified single-pass perception}} \\
\textbf{Soccer4D} & 64.0 & \underline{68.5}/\underline{83.6} & 31.8/\textbf{56.7} & \textbf{94.0}/\textbf{96.0} & \textbf{96.7}/\textbf{98.6} & \underline{90.5}/93.7 & \textbf{92.9} & \textbf{65.4} & \textbf{84.7} & \underline{89.8} & \underline{63.2} & \underline{84.7} \\
\bottomrule
\end{tabular*}
\caption{\textbf{Unified 2D perception comparison (\%) on 2D ball detection, 2D person detection, and 3-class player role classification.}
All benchmarks use original ground truth (\textbf{bold}: best, \underline{underlined}: second); $\text{AR}_{50}@K$ measures threshold-free recall at $\mathrm{IoU}\!\ge\!0.50$ within top-$K$ detections ($K{=}3$ for single-ball candidates, $K{=}100$ for persons); Pl., GK, and Ref.\ denote \emph{player}, \emph{goalkeeper}, and \emph{referee}.
FPS is measured on one A800 GPU ($736\!\times\!1280$ ours, $1280$ YOLO, $640$ RT-DETR-X, $512$ SoccerMaster).}
\label{tab:perception_2d}
\end{table*}

\paragraph{2D ball detection.}
\tabref{tab:perception_2d} compares Soccer4D against zero-shot COCO detectors~\cite{jocher2023yolov8,jocher2024yolo11,jocher2026yolo26,zhao2024detrs} and soccer baselines~\cite{gutierrez2025soccernetv3d,yang2026soccermaster} on original ground truth across \texttt{SNv3D}~\cite{gutierrez2025soccernetv3d}, unseen \texttt{GSR-2025}~\cite{somers2024gsr}, \texttt{SNv3}~\cite{cioppa2022soccernetv3}, and \texttt{WorldPose}~\cite{jiang2024worldpose}, pairing $\text{AP}_{50}$ with top-3 ball recall ($\text{AR}_{50}@3$, matching \secref{sec:exp_perception_setup}).
On \texttt{SNv3D}, Soccer4D ($68.5\%/83.6\%$) far surpasses zero-shot detectors ($17.5$--$34.8\%$) and raw-box \texttt{YOLO-SN-Ball} ($59.2\%/70.5\%$), trailing only our single-class ball teacher \texttt{YOLO-SN-Ball-Opt} ($83.7\%/90.9\%$) trained directly on \texttt{SNv3D} while Soccer4D shares one backbone across four classes, 3D meshes, and ball height.
On unseen \texttt{GSR-2025}, Soccer4D ranks \textbf{first overall} in $\text{AR}_{50}@3$ ($56.7\%$ vs.\ $56.2\%$): prioritizing top-3 recall (\texttt{P2} features, $2.5\times$ ball weighting) over standalone $\text{AP}_{50}$ ($31.8\%$ vs.\ $38.8\%$), it delegates false-positive rejection to downstream tracking and VLM verification (\secref{sec:vlm}).

\paragraph{2D person detection and roles.}
For 2D persons ($\text{AP}_{50}/\text{AR}_{50}@100$), Soccer4D ranks \textbf{first} on \texttt{SNv3} ($94.0\%/96.0\%$) and \texttt{WorldPose} ($96.7\%/98.6\%$)---beating \texttt{SoccerMaster} ($78.9\%/87.2\%$, $93.5\%/97.8\%$) at $1.8\times$ speed ($64.0$ vs.\ $36.2$\,FPS)---and second in $\text{AP}_{50}$ on unseen \texttt{GSR} ($90.5\%$ vs.\ $92.2\%$).
On 3-class roles, Soccer4D beats \texttt{SoccerMaster} across all classes on \texttt{SNv3} ($92.9/65.4/84.7\%$ vs.\ $79.2/46.8/73.5\%$) and generalizes well to \texttt{GSR} (\emph{player} $89.8\%$, \emph{referee} $84.7\%$); lower \emph{goalkeeper} $\text{AP}_{50}$ reflects the pseudo-labeler's goalkeeper accuracy ($46.8\%$ on \texttt{SNv3}) and shared 3D mesh capacity.

\subsection{3D Player Mesh Reconstruction}
\label{sec:exp_mesh3d}

\begin{table}[t]
\centering
\footnotesize
\setlength{\tabcolsep}{1.5pt}
\begin{tabular*}{\columnwidth}{@{\extracolsep{\fill}}lrrrr@{}}
\toprule
Method & Cov. (\%)$\uparrow$ & MPJPE$\downarrow$ & PVE$\downarrow$ & Pelvis$\downarrow$ \\
\midrule
\multicolumn{5}{@{}l}{\emph{Full test set (13,141 frames)}} \\
HMR~2.0~\cite{goel2023humans} & \textbf{99.3} & 79.2 & --- & 3.67 \\
SMPLer-X-B32~\cite{cai2023smplerx} & \textbf{99.3} & 79.9 & 98.2 & 4.05 \\
SAT-HMR~\cite{su2025sathmr} & 79.0 & 120.3 & --- & 6.11 \\
\textbf{Soccer4D} & 99.2 & \textbf{38.9} & \textbf{44.2} & \textbf{1.44} \\
\midrule
\multicolumn{5}{@{}l}{\emph{Stress test (top 5,000 player instances by Soccer4D PVE)}} \\
codex (GPT 6.3 astra) alone & 96.1 & 179.57 & 211.15 & 8.79 \\
Soccer4D & 100.0 & 90.32 & 104.34 & 1.92 \\
Soccer4D + codex (GPT 6.3 astra) & 100.0 & \textbf{88.65} & \textbf{103.20} & 1.92 \\
\bottomrule
\end{tabular*}
\caption{\textbf{3D player meshes on WorldPose.}
We report MPJPE and PVE in mm and pelvis error in m.}
\label{tab:mesh_3d}
\end{table}

\paragraph{Evaluation protocol.}
On \texttt{WorldPose}~\cite{jiang2024worldpose}, we match person boxes with the Hungarian algorithm and retain pairs with $\mathrm{IoU}\ge 0.30$.
Coverage is the fraction of 190,333 test annotations matched.
For matched players, we measure pelvis-relative mean per-joint position error (MPJPE) over 22 joints and per-vertex error (PVE) over 10,475 \mbox{SMPL-X} vertices (mean Euclidean distances), plus camera-space pelvis error.
We omit PVE for SMPL meshes due to their different topology.

\begin{figure*}[t]
\centering
\includegraphics[width=\textwidth]{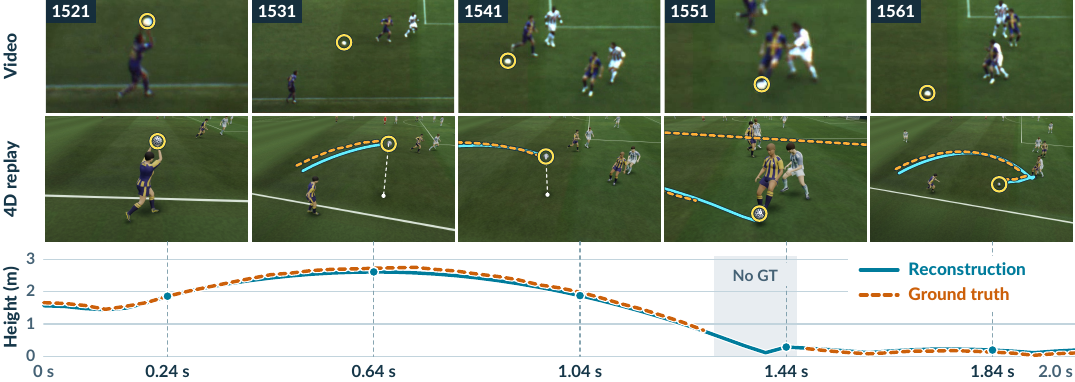}
\caption{\textbf{A throw-in on ISSIA-Soccer} (\texttt{cam1}, frames 1515--1565, 25\,fps).
Yellow rings mark the ball in each video crop and the matching 4D replay. Trails and heights compare the reconstruction with ground truth, which is missing for frames 1548--1551.}
\label{fig:issia}
\end{figure*}

\paragraph{Results.}
Only Soccer4D uses WorldPose supervision (\secref{sec:exp_perception_setup}).
It achieves 44.2\,mm PVE at 99.2\% coverage on the full test set (\tabref{tab:mesh_3d}).
The stress test covers the 5,000 player instances with the highest Soccer4D PVE in 1,000 high-error frames from one match.
The two rows labeled \emph{codex (GPT 6.3 astra)} evaluate visual pose estimation alone and refinement of Soccer4D poses.
On this subset, refinement lowers Soccer4D's PVE from 104.34 to 103.20\,mm.

\subsection{Ball Height Prediction}
\label{sec:exp_height}

For all 3,708 labeled frames of the held-out Dual-View Broadcast match, Codex estimates ball center height directly from unmarked broadcast images, without detections, tracks or camera parameters.
Each target is shown with full frames from 0.40 and 0.16\,s earlier when available.
We freeze all estimates before selecting the 3,528 frames (95.15\%) with valid Soccer4D predictions (\secref{sec:exp_perception_setup}).
Before trajectory fitting, mean absolute error (MAE) on these frames is 0.227\,m for Codex and 0.217\,m for Soccer4D (\tabref{tab:ball_height}).

\setcounter{topnumber}{1}
\begin{table}[t]
\centering
\footnotesize
\setlength{\tabcolsep}{1.5pt}
\begin{tabular*}{\columnwidth}{@{\extracolsep{\fill}}lccc@{}}
\toprule
& \multicolumn{3}{c}{MAE (m)$\downarrow$} \\
\cmidrule(l){2-4}
Method & All heights & Low & High \\
\midrule
Fixed 0.11\,m & 0.385 & \textbf{0.093} & 1.562 \\
Soccer4D & \textbf{0.217} & 0.128 & \textbf{0.574} \\
Codex (GPT 6.3 astra) alone  & 0.227 & 0.119 & 0.665 \\
\bottomrule
\end{tabular*}
\caption{\textbf{Ball height on Dual-View Broadcast.}
Mean absolute error (MAE) on 3,528 frames; Low $\le 0.50$\,m, High $>0.50$\,m.}
\label{tab:ball_height}
\end{table}

\subsection{3D Ball Position Estimation}
\label{sec:exp_ball3d}

We evaluate ISSIA-Soccer~\cite{dorazio2009issia,gutierrez2025soccernetv3d} views \texttt{cam1} and \texttt{cam2} separately.
Excluding 57 labels with cross-view inconsistencies or 3D jumps leaves 706 for all methods (\tabref{tab:ball3d}).
On seven detector-selected clips, Soccer4D back-projects box centers at predicted heights using estimated cameras.
Codex alone calibrates from pitch lines and back-projects centers and heights interpolated between keyframes.
\fitg{}~\cite{grad2026physics} fits arcs and rolls between touches and bounces identified by Codex.
Fusion combines these fits with Soccer4D and contact cues (\secref{sec:ball}).
Reprojection review corrects visibility, centers and heights. Codex fills remaining gaps.

\begin{table}[!t]
\centering
\footnotesize
\setlength{\tabcolsep}{1.5pt}
\begin{tabular*}{\columnwidth}{@{\extracolsep{\fill}}lrrrr@{}}
\toprule
& \multicolumn{2}{c}{All 706 labels} & \multicolumn{2}{c}{265 shared labels} \\
\cmidrule(lr){2-3}\cmidrule(l){4-5}
Method & Covered$\uparrow$ & R@1\,m$\uparrow$ & Mean$\downarrow$ & P90$\downarrow$ \\
\midrule
Soccer4D & 551 (78.0\%) & 13.7\% & 3.195 & 5.840 \\
codex (GPT 6.3 astra) alone & \textbf{702 (99.4\%)} & 86.8\% & 0.374 & 0.705 \\
\midrule
\multicolumn{5}{@{}l}{\emph{Event plans from codex (GPT 6.3 astra)}} \\
\fitg{} (arcs + rolls) & 271 (38.4\%) & 35.1\% & 0.349 & 0.849 \\
Fusion + review & \textbf{702 (99.4\%)} & \textbf{90.1\%} & \textbf{0.326} & \textbf{0.613} \\
\bottomrule
\end{tabular*}
\caption{\textbf{3D ball position on ISSIA-Soccer.}
1\,m 3D recall (R@1\,m; missing count as misses) and mean/90th-percentile errors (m).}
\label{tab:ball3d}
\end{table}

Depth errors limit Soccer4D to 13.7\% recall at 1\,m (3.195\,m mean error).
\mbox{\fitg{}} averages 0.349\,m but covers only 38.4\%.
Fusion + review covers 702/706 labels (99.4\%) and reaches 90.1\% recall (251/271 \fitg{} labels and 385/431 others) vs.\ 86.8\% for Codex.
Fusion's mean/P90 errors (0.326/0.613\,m) are lowest on the 265 shared labels.
\figref{fig:issia} shows the ball and players after joint refinement.

\section{Conclusion}
\label{sec:conclusion}

We presented Soccer4D, a monocular 4D reconstruction system coupling specialist perception and physics solvers with vision-language reasoning to recover 3D ball paths and articulated players.
Closing the loop among semantic planning, physics auditing, and visual refinement outperforms standalone perception, physics, and VLM baselines.
Beyond tackling dense occlusions and real-time efficiency, pairing metric 3D solvers with semantic visual reasoning offers a general paradigm for 4D understanding of dynamic multi-agent scenes.

{\small
\bibliographystyle{ieeenat_fullname}
\bibliography{literature}
}
\clearpage
\appendix
\newcommand{\dmJointCount}{1,880}
\newcommand{\dmJointBefore}{6.49}
\newcommand{\dmJointAfter}{1.43}
\newcommand{\dmSilBefore}{12.12}
\newcommand{\dmSilAfter}{5.25}
\newcommand{\dmContacts}{11}
\newcommand{\dmInitialMax}{1.337}
\newcommand{\dmContactMin}{0.126}
\newcommand{\dmContactMax}{0.184}
\newcommand{\dmFrames}{878}
\newcommand{\dmSeconds}{17.56}
\newcommand{\dmFps}{50}
\newcommand{\dmActors}{40}
\newcommand{\dmPeak}{14.45}
\newcommand{\dmDetector}{619}
\newcommand{\dmReviewed}{226}
\newcommand{\dmEstimated}{33}
\newcommand{\dmObserved}{845}
\newcommand{\dmBallMedian}{0.185}

\renewcommand{\thefigure}{S\arabic{figure}}
\renewcommand{\thetable}{S\arabic{table}}
\renewcommand{\theequation}{S\arabic{equation}}
\setcounter{figure}{0}
\setcounter{table}{0}
\setcounter{equation}{0}
\setcounter{topnumber}{2}
\setlength{\textfloatsep}{7pt plus 2pt minus 2pt}
\setlength{\dbltextfloatsep}{8pt plus 2pt minus 2pt}
\captionsetup{skip=3.5pt}
\twocolumn[{%
  \renewcommand\twocolumn[1][]{#1}%
  \begin{center}
    {\Large \textbf{\thetitle}\par}
    \vspace{0.2em}
    {\Large Supplementary Material\par}
    \vspace{0.5em}
  \end{center}
  \captionsetup{type=figure}
  \centering
  \includegraphics[width=\textwidth]{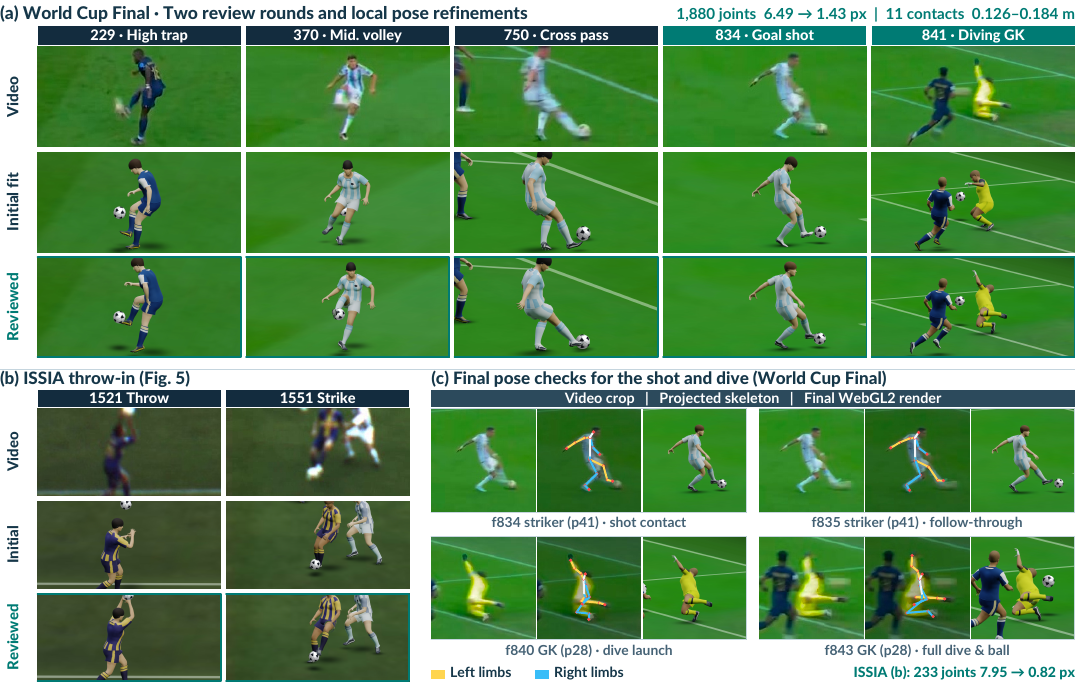}
  \caption{\textbf{Player poses and ball contacts before and after visual review.}
  \textbf{(a)}~The 2022 World Cup Final broadcast (\dmFps\,fps) and both fits use identical crops.
  After two review rounds, we used adjacent frames to refine the striker's pose and head orientation (834) and the poses of the foreground runner and goalkeeper (841).
  The median residual over \dmJointCount{} annotated joints changes from $\dmJointBefore$ to $\dmJointAfter$\,px.
  The clip has no independent 3D ground truth.
  \textbf{(b)}~On the ISSIA-Soccer throw-in (\figref{fig:issia}), review raises the thrower's hands (1521) and adjusts the return kick (1551), reducing the residual over 233 joints from $7.95$ to $0.82$\,px.
  \textbf{(c)}~The final fit pairs each video crop with the projected skeleton and a new render for the striker (834, 835) and goalkeeper (840, 843).}
  \label{fig:supp_review}
  \par\smallskip
}]

\begin{figure*}[t]
  \centering
  \includegraphics[width=\textwidth]{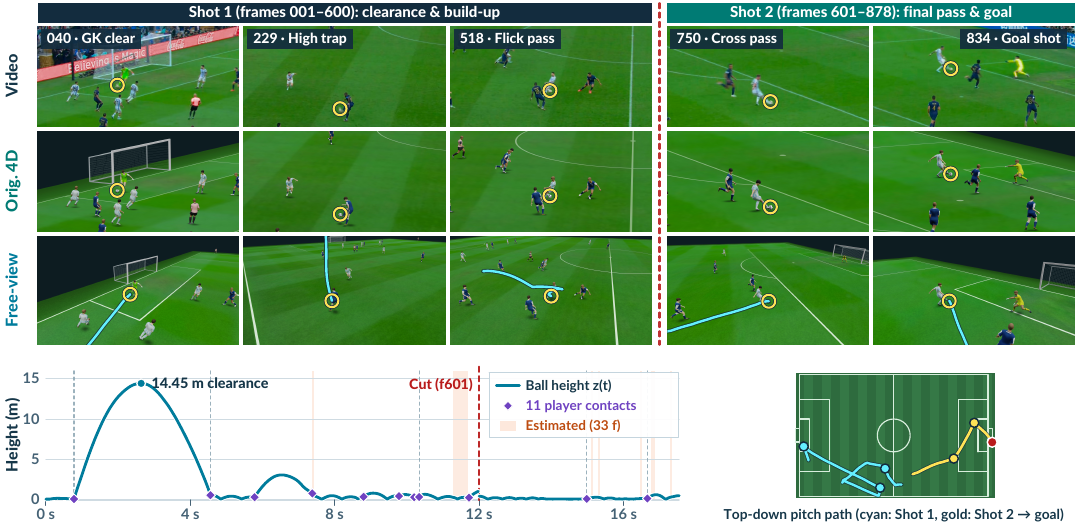}
  \caption{\textbf{4D reconstruction across a broadcast camera cut (2022 World Cup Final, \dmFrames{} frames, \dmSeconds\,s at \dmFps\,fps).}
  The top three rows show video, renders from the broadcast camera and close-ups from a new viewpoint with cyan ball trails.
  The columns follow the clearance (040), high trap (229), flick (518), pass (750) and left-footed shot (834).
  At bottom left, ball height peaks at $\dmPeak$\,m. Purple diamonds mark \dmContacts{} annotated contacts, shading marks \dmEstimated{} frames with estimated ball positions and the red dashed line marks the cut at frame 601.
  At bottom right, the $105\!\times\!68$\,m pitch map traces the ball through Shot~1 (cyan) and Shot~2 (gold).}
  \label{fig:supp_dimaria}
\end{figure*}

\section{Iterative Visual Review and Joint 4D Refinement}
\label{sec:supp_review}

This supplement details our closed-loop visual review (\secref{sec:supp_review}), showcases a 17.6\,s broadcast play across a camera cut (\secref{sec:supp_long}), gives implementation details (\secref{sec:supp_details}), and presents extended ablations and visuals (\secref{sec:supp_exp}).

Single-pass planning produces a solid initial 4D scene, yet broadcast-view renders often reveal subtle errors---such as low arms on a throw-in, a kicking foot behind the ball, or an ID swap after players cross.
Soccer4D closes this loop by comparing WebGL2 renders against the original video and jointly refining all players and the ball.

\paragraph{Four-sheet visual comparison and sparse patches.}
We split the shot into 60-frame windows and run up to two rounds.
In each window, the VLM inspects four original-camera sheets:
(1)~broadcast frames paired with WebGL2 renders (plus grass-edge strips to spot turf artifacts),
(2)~player crops pairing the video, projected 22-joint skeleton (yellow left, blue right), and WebGL2 render,
(3)~per-frame ball crops with projected crosshairs to reject boots, chalk, or spare balls, and
(4)~a player grid for kit colors and track breaks, with optional \texttt{detail\_frames} for fast actions.
Rather than predicting 3D coordinates directly, the VLM outputs a sparse JSON patch (or \texttt{\{\}} if clean) listing only needed edits: visible 2D joint pixels, verified ball centers, occluded/offscreen flags, contacts, front/behind depth order, kit/ID links, and undo keys (\texttt{remove}).

\paragraph{Joint 4D player--ball optimization.}
Merged patches are always re-applied from the same initial perception outputs so edits remain reversible.
Keeping SMPL-X bone lengths fixed, we optimize per-observation $\mathrm{SO}(3)$ rotation residuals $\Delta\boldsymbol{\omega}_k \in \R^{22\times 3}$ around the native mesh ($\vect R_k^{\rm loc}=\vect R_k^{\rm native}\exp(\Delta\boldsymbol{\omega}_k)$) and pelvis shifts $\Delta\vect p_k \in \R^3$, jointly with 3D ball offsets $\Delta\vect X_t \in \R^3$, over 260 cosine-decayed Adam steps minimizing four intuitive terms:
\begin{equation}
  \mathcal{L}_{\rm joint} =
  \mathcal{L}_{\rm img} + \mathcal{L}_{\rm contact} + \mathcal{L}_{\rm reg} + \mathcal{L}_{\rm dyn}.
  \label{eq:supp_joint}
\end{equation}
\begin{itemize}
  \item \textbf{Image alignment ($\mathcal{L}_{\rm img}$):} pulls projected joints to VLM-marked 2D pixels (relaxing mesh priors over $\pm 0.16$\,s), aligns the ball to reviewed/detected centers ($2\times$ weight on reviewed centers, with $k_1$), and adds a bidirectional turf-chroma silhouette loss keeping limbs inside the player mask.
  \item \textbf{Contacts and depth order ($\mathcal{L}_{\rm contact}$):} pulls the striking joint to $0.145$\,m from the 3D ball center at confirmed touches and enforces a $0.22$\,m ray margin for \emph{front}/\emph{behind} occlusion order.
  \item \textbf{Pose, ground, and ball priors ($\mathcal{L}_{\rm reg}$):} regularizes rotations toward native/initial poses, bounds pelvis drift and knee twist, grounds the lowest sole, and enforces $z_t \ge 0.11$\,m ($0.11$\,m at bounces).
  \item \textbf{Smoothness and gravity ($\mathcal{L}_{\rm dyn}$):} penalizes joint/orientation jitter and non-ballistic ball acceleration ($-9.81\,\vect e_z/f^2$), breaking stencils at contacts, bounces, and cuts.
\end{itemize}
For the finish in \figref{fig:supp_review}, we also used image bounds on head and glove projections and a soft depth constraint on the goalkeeper's far arm during occlusion.
These constraints are excluded from the annotated joint count.
Reviewed links reconnect occluded tracks via $\mathrm{SO}(3)$ interpolation with preserved foot clearance, while a ground-only turf mosaic fuses foreground-masked, excess-green-filtered frames by temporal median and Gaussian hole filling so geometric pitch lines and goals render without player ghosts.

\begin{figure*}[t]
  \centering
  \includegraphics[width=\textwidth]{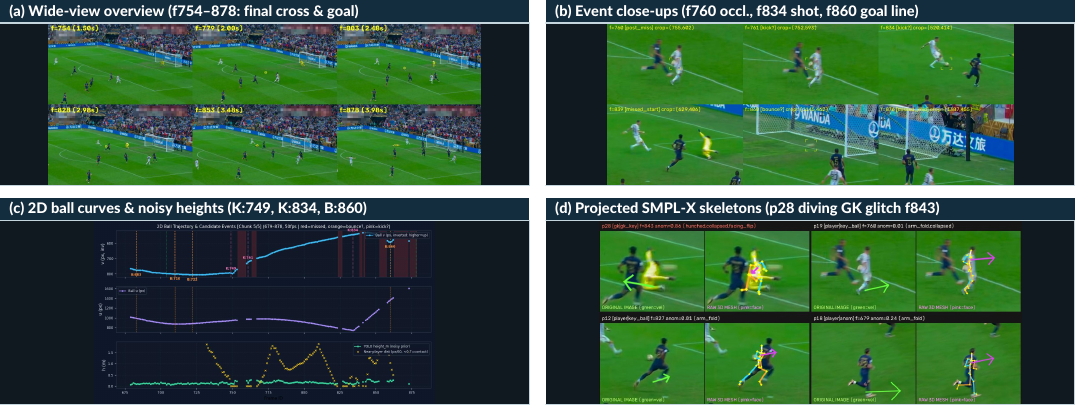}
  \caption{\textbf{Multimodal VLM event planning pack on the 2022 World Cup Final (Chunk~5/5, frames 679--878).}
  Each ${\sim}4.5$\,s window pairs a numeric brief with four compact sheets:
  \textbf{(a)}~wide-view frames for team colors and pan,
  \textbf{(b)}~zoomed event crops capturing the defender occlusion (f760), left-footed finish (f834), diving keeper (f839), and goal-line bounce (f860),
  \textbf{(c)}~2D ball curves $(u_t, v_t)$ and noisy height priors highlighting velocity kinks at \texttt{K:749}, \texttt{K:834}, and \texttt{B:860}, and
  \textbf{(d)}~projected SMPL-X skeletons flagging the diving goalkeeper's initial pose collapse (\texttt{p28}, f843).}
  \label{fig:supp_vlm_pack}
\end{figure*}

\section{Long-Horizon 4D Broadcast Reconstruction}
\label{sec:supp_long}

\figref{fig:supp_dimaria} follows \dmActors{} tracked actors through a World Cup Final counterattack.
We link identities across the camera cut at frame 601 and suspend motion smoothing at the cut.
Of \dmFrames{} frames, \dmDetector{} use detected ball centers, \dmReviewed{} use centers from visual review and \dmEstimated{} rely on estimated positions.
Median ball reprojection error is $\dmBallMedian$\,px over the \dmObserved{} observed frames.
After two review rounds and local pose refinements during the finish, the silhouette cost changes from $\dmSilBefore$ to $\dmSilAfter$.
At the \dmContacts{} annotated contacts, distances from the selected foot joints to the ball center range from $\dmContactMin$ to $\dmContactMax$\,m, with an initial maximum of $\dmInitialMax$\,m.
These measures describe fit to the broadcast. Depth remains uncertain during the high clearance (frames 44--224) and the finish (834--860).

\section{Additional Method and Implementation Details}
\label{sec:supp_details}

\subsection{Calibration and Perception Training Recipe}
\label{sec:supp_calib_perc}
\paragraph{Chalk refinement and radial distortion gate.}
After screening PnLCalib~\cite{gutierrez2026pnlcalib} (\secref{sec:calib}), two-stage Levenberg--Marquardt aligns projected pitch lines to orientation-matched chalk distance maps (Huber scale $20$\,px, then $4$\,px on thinned centerlines).
On static cameras, a spatially balanced 25\% tile fold (covering center and borders) is held out before fitting; radial distortion $k_1$ is kept only if chalk RMSE improves by $\ge 3\%$ on \emph{both} full and held-out sets with $\le 0.05$\,px border degradation.
On moving cameras, forward--backward Lucas--Kanade background flow bridges uncalibrated gaps and distributes drift linearly to the next valid anchor.

\paragraph{Perception architecture and losses.}
\tabref{tab:supp_hparams} summarizes the exact configurations for Stage~1 (4-class detection + focal-invariant SMPL-X mesh head) and Stage~2 (causal ball height head).
Adding stride-4 \texttt{P2} to YOLO11x retains $>93\%$ of COCO pretrained weights while doubling resolution for 6--12\,px balls; the Gaussian NWD auxiliary loss~\cite{wang2021nwd} gives smooth gradients even on non-overlapping ball boxes.
Stage~2 pools frozen FPN features on two crop scales (including a 4-row vertical \texttt{P3} strip capturing airborne turf shadows) and fuses them with ray geometry inside a 25-frame causal GRU.
Subpixel centering subtracts the temporal median background (restoring luminance on chalk crossings) or suppresses local turf, falling back under player overlap or low SNR.

\begin{table}[t]
  \centering
  \scriptsize
  \setlength{\tabcolsep}{2.5pt}
  \begin{tabular}{@{}lp{0.75\columnwidth}@{}}
    \toprule
    Module & Key Configuration and Hyperparameters \\
    \midrule
    \textbf{Stage 1} & \raggedright YOLO11x+\texttt{P2}--\texttt{P5} ($57.8$\,M), $736\!\times\!1280$, BF16, 40\,ep $\times$ 600 steps, batch 128 (8$\times$A800), AdamW (2-ep warmup); LRs $2.5\!\times\!10^{-4}$/$10^{-3}$/$5\!\times\!10^{-4}$ (backbone/det/mesh). Det: box $7.5$, cls $0.5$ ($[2.5,1,2,1.8]$), DFL $1.5$, NWD $2.0$ ($C{=}12$\,px). Mesh: $7\!\times\!7$ RoIAlign (\texttt{P2}--\texttt{P4}, $1.1\times$), 3-layer Transformer ($d{=}512$, 8 heads), $H_{\rm ref}{=}1.70$\,m, global wt $0.25$ ($w_{\rm 3D}{=}50$, $w_{\rm logZ}{=}w_{\rm rel}{=}15$, $w_{\rm 2D}{=}10$, $w_{\rm box}{=}8$).\tabularnewline
    \midrule
    \textbf{Stage 2} & \raggedright Frozen FPN + $96/384$\,px crops + 2-layer causal GRU (25\,f, hidden 128, embed 256, drop $0.2$, prior $0.2$\,m); 65\,ep (patience 15), batch 512, AdamW $5\!\times\!10^{-4}$, $\mathcal{L}_{\rm 3D}$, 3-seed mean.\tabularnewline
    \midrule
    \textbf{Ball \& Plan} & \raggedright Sparse trust-region LS; \fitg{} span $\ge 8$\,f and $\ge 0.36$\,s; ${\sim}4.5$\,s windows ($1$\,s overlap); review gate: RMSE $>8$\,px, $g\notin(6.45,11.75)$\,m/s$^2$, or roll with $h_t\ge 0.9$\,m for $\ge 0.32$\,s.\tabularnewline
    \midrule
    \textbf{Review Fit} & \raggedright 60-frame windows, $\le 2$ rounds, 260 Adam steps (cosine); LRs $0.042$ ($\Delta\boldsymbol{\omega}$), $0.019$ ($\Delta\vect p, \Delta\vect X$); contact $0.145$\,m; depth order $0.22$\,m.\tabularnewline
    \bottomrule
  \end{tabular}
  \caption{\textbf{Summary of architecture and solver hyperparameters.}}
  \label{tab:supp_hparams}
\end{table}

\begin{figure*}[t]
  \centering
  \includegraphics[width=\textwidth]{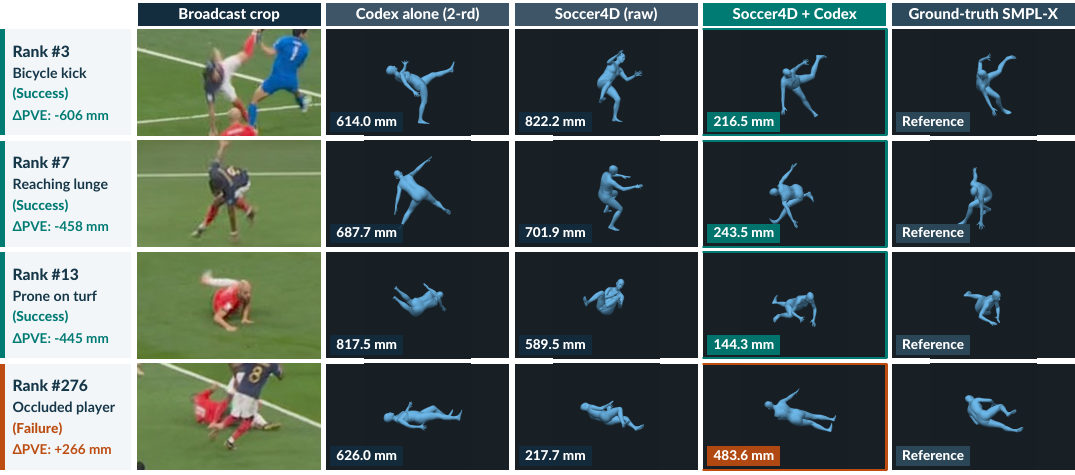}
  \caption{\textbf{Qualitative 3D player meshes on the WorldPose 5,000-instance stress test.}
  Columns compare the broadcast crop, Codex alone (after 2 review rounds), raw Soccer4D, Soccer4D + Codex, and GT SMPL-X (pelvis-aligned orthographic view; PVE in mm).
  \textbf{Top three rows (successes):} On extreme poses (bicycle kick, lunge, prone player), review corrects severe orientation flips in raw Soccer4D and cuts PVE by $445$--$606$\,mm.
  \textbf{Bottom row (failure):} Heavy occlusion by a foreground defender misleads review ($+266$\,mm PVE).}
  \label{fig:supp_worldpose}
\end{figure*}

\subsection{Ball Trajectory Fusion and Kinematic Smoothing}
\label{sec:supp_ball_kin}
\begin{figure}[t]
  \centering
  \includegraphics[width=0.72\columnwidth]{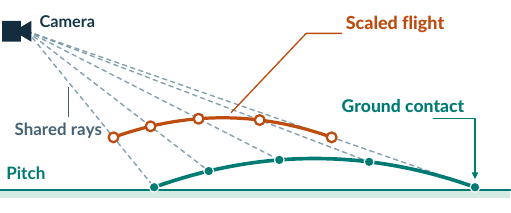}
  \caption{\textbf{Monocular scale ambiguity in free flight.}
  Scaling a zero-drag parabola toward the camera center (orange, $0.68\times$) keeps every sample on the viewing rays of the ground-anchored flight (teal); one contact height ($z=0.11$\,m) breaks this ambiguity.}
  \label{fig:supp_ambiguity}
\end{figure}

\paragraph{Adaptive \fitg{} weighting and flight fallback.}
\figref{fig:supp_ambiguity} shows why single-view free flight is scale-ambiguous without a contact height.
In global fusion (\secref{sec:ball}), each accepted \fitg{} arc gets adaptive noise scales from its reprojection quality $q_r=(1+(\text{RMSE}/3)^2)^{-1/2}$, gravity quality $q_g=(1+|g_{\rm fit}-9.81|/4.5)^{-1}$, and VLM trust $\tau\in(0,1]$:
{\small
\begin{equation}
  \sigma_z = \frac{0.08}{\max(0.20, q_r q_g \tau)},\quad
  \sigma_{xy} = \frac{0.35}{\max(0.25, q_r \tau)},
  \label{eq:supp_sigma}
\end{equation}
}%
with tighter $\sigma_z=0.04/\max(0.35, q_r\tau)$ on verified rolls.
Learned heights use a soft Huber scale ($\sigma=0.90$\,m, or $0.38$\,m on released rolls), while ballistic smoothness targets $-9.81\,\vect e_z/f^2$ and breaks across contacts and camera jumps $>2.5^\circ$/frame.
When \fitg{} rejects a long contact-bounded flight ($1$--$5$\,s), an 8-parameter endpoint-preserving fallback (subframe delays, drag, lateral bend/skew, gravity asymmetry) is fitted with and without heights; their max separation (\texttt{hypothesis\_gap\_m}) flags depth uncertainty without fabricating hard measurements.
Rapid bounces ($\le 0.38$\,s) use a dedicated gravity-locked micro-bounce cascade.

\paragraph{Kinematic $\mathrm{SO}(3)$ smoothing and VLM pack.}
For players (\secref{sec:players}), we reject 1--3 frame spikes against flanking geodesic midpoints---preserving dives/slides longer than 3 frames---and run 6 passes of intrinsic $\mathrm{SO}(3)$ binomial smoothing ($[0.25,0.5,0.25]$).
At confirmed kicks with depth-verified balls, 5-DoF bounded leg IK adjusts only the striking hip ($\pm 36^\circ/10^\circ/16^\circ$), knee ($\pm 24^\circ$ in $[-0.03,2.45]$\,rad), and ankle ($\pm 12^\circ$), verifying sole clearance and cosine-blending over $\pm 0.20$\,s.
\figref{fig:supp_vlm_pack} shows the four planning sheets inspected by the VLM on Chunk~5 of the World Cup clip (\figref{fig:supp_dimaria}).

\begin{table}[t]
  \centering
  \footnotesize
  \renewcommand{\arraystretch}{0.94}
  \setlength{\tabcolsep}{1.8pt}
  \begin{tabular*}{\columnwidth}{@{\extracolsep{\fill}}lrrrrr@{}}
    \toprule
    Method & Cov.\,(\%) & MPJPE & PA-MPJPE & PVE & Pelvis \\
    \midrule
    \multicolumn{6}{@{}l}{\emph{All 5,000 stress-test instances (matching \tabref{tab:mesh_3d})}} \\
    Codex alone (initial) & 90.4 & 235.16 & 140.19 & 288.66 & 12.82 \\
    Codex alone (round 1) & 95.9 & 180.46 & 125.46 & 212.53 & 9.23 \\
    Codex alone (round 2) & 96.1 & 179.57 & 125.43 & 211.15 & 8.79 \\
    Soccer4D & 100.0 & 90.32 & 61.12 & 104.34 & 1.92 \\
    Soccer4D + Codex & 100.0 & \textbf{88.65} & \textbf{60.94} & \textbf{103.20} & 1.92 \\
    \midrule
    \multicolumn{6}{@{}l}{\emph{Common-matched 4,805 instances (identical players for all methods)}} \\
    Codex alone (round 2) & 100.0 & 179.57 & 125.43 & 211.15 & 8.79 \\
    Soccer4D & 100.0 & 89.79 & 60.79 & 103.61 & 1.82 \\
    Soccer4D + Codex & 100.0 & \textbf{87.99} & \textbf{60.56} & \textbf{102.34} & 1.82 \\
    \bottomrule
  \end{tabular*}
  \caption{\textbf{WorldPose stress-test breakdown.}
  MPJPE, PA-MPJPE, and PVE in mm; pelvis in m.
  On the 440 reviewed edits, mean PVE drops from $206.35$ to $193.33$\,mm ($-13.02$\,mm).}
  \label{tab:supp_wp}
\end{table}

\begin{figure*}[t]
  \centering
  \includegraphics[width=\textwidth]{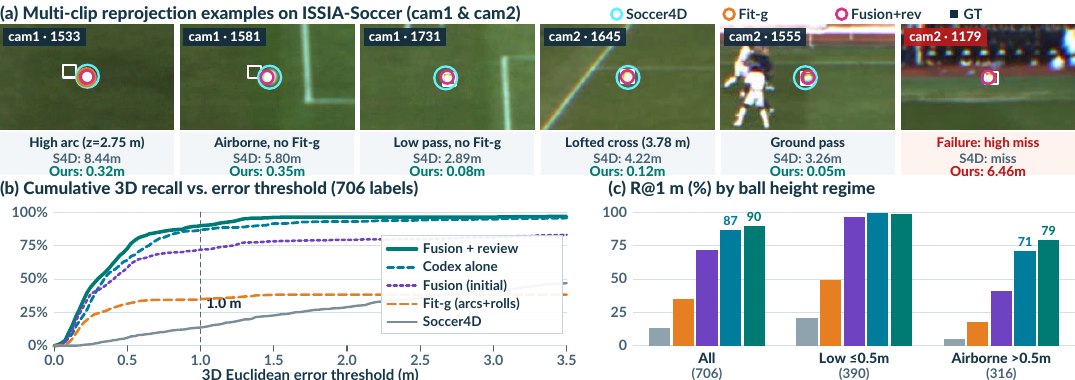}
  \caption{\textbf{ISSIA-Soccer multi-clip ball localization and error analysis.}
  \textbf{(a)}~Diverse \texttt{cam1} and \texttt{cam2} crops overlaid with projected centers from Soccer4D (cyan), \fitg{} (orange), Fusion + review (magenta), and GT (white square projected via our monocular camera).
  Fusion + review recovers accurate 3D balls even without \fitg{} (\texttt{cam1} 1581, \texttt{cam2} 1645), whereas \texttt{cam2} 1179 shows a failure on an unanchored $5.22$\,m lofted ball with a missed detection ($6.46$\,m error).
  \textbf{(b)}~Cumulative 3D recall over all 706 filtered labels.
  \textbf{(c)}~1\,m recall by height regime: Fusion + review matches Codex on low balls ($98.7\%$ vs.\ $99.5\%$) and gains $+8.2$\,pt on airborne balls ($79.4\%$ vs.\ $71.2\%$).}
  \label{fig:supp_issia_ball}
\end{figure*}

\section{Extended Quantitative Analysis and Visualizations}
\label{sec:supp_exp}

\subsection{WorldPose Stress Test and Broadcast Ball Height}
\label{sec:supp_wp_height}
\paragraph{WorldPose 5,000-instance stress test.}
In \tabref{tab:mesh_3d}, the stress test takes the 5,000 matched instances with highest raw Soccer4D PVE ($\ge 59.05$\,mm) across 1,000 hard \texttt{FRA\_MOR} frames (no boxes, ranks, or GT shown).
\tabref{tab:supp_wp} shows that:
(1)~two review rounds markedly improve Codex alone ($288.7 \to 211.1$\,mm PVE; cov.\ $90.4\% \to 96.1\%$), yet specialist perception remains $>2\times$ better in PVE and $4.5\times$ better in depth ($1.92$ vs.\ $8.79$\,m);
(2)~the 4,805 common-matched instances keep the same ranking ($211.2$ vs.\ $103.6$ vs.\ $102.3$\,mm); and
(3)~across the 440 edited instances ($234$ improved, $206$ regressed), mean PVE drops from $206.35$ to $193.33$\,mm (\figref{fig:supp_worldpose}).
On the full WorldPose test set, SMPLer-X-S32/L32/H32 ($86.6/80.2/78.9$\,mm MPJPE) and Multi-HMR ($175.7$\,mm zero-shot at $1.7\%$ cov.; $61.8$\,mm fine-tuned at $53.1\%$ cov.) reinforce our \texttt{P2}--\texttt{P4} design ($38.9$\,mm, $99.2\%$ cov., $64$\,FPS), while close-up EMDB-1 favors generic Multi-HMR ($72.0$\,mm).

\paragraph{Dual-View Broadcast ball height.}
On the 3,528 paired frames ($95.15\%$ of 3,708 labels; 2,827 Low, 701 High; \tabref{tab:ball_height}), Soccer4D beats Codex alone in tail error (P90 $0.570$ vs.\ $0.609$\,m; High P90 $1.113$ vs.\ $1.396$\,m) and $<0.5$\,m accuracy ($87.9\%$ vs.\ $87.6\%$) at $64$\,FPS, with a 10k-clip-bootstrap MAE gap of $+0.011$\,m (95\% CI $[-0.011, +0.034]$\,m).

\subsection{ISSIA-Soccer Ablations and Filtering Audit}
\label{sec:supp_issia}
\begin{table}[t]
  \centering
  \footnotesize
  \renewcommand{\arraystretch}{0.92}
  \setlength{\tabcolsep}{1.6pt}
  \begin{tabular*}{\columnwidth}{@{\extracolsep{\fill}}lrrrrrr@{}}
    \toprule
    & \multicolumn{4}{c}{All labels (\%, m)} & \multicolumn{2}{c}{R@1\,m (\%)} \\
    \cmidrule(lr){2-5}\cmidrule(l){6-7}
    Method & Cov. & R@1m$\uparrow$ & Mean$\downarrow$ & P90$\downarrow$ & Low & High \\
    \midrule
    \multicolumn{7}{@{}l}{\emph{Filtered test set (706 labels; Low $\le 0.5$\,m: 390, High $>0.5$\,m: 316)}} \\
    Soccer4D & 78.0 & 13.7 & 3.515 & 6.665 & 20.8 & 5.1 \\
    \fitg{} (arcs+rolls) & 38.4 & 35.1 & \textbf{0.348} & \textbf{0.807} & 49.2 & 17.7 \\
    Fusion (initial) & 92.5 & 72.1 & 1.484 & 3.481 & 96.9 & 41.5 \\
    Fusion + clip rev. & 96.0 & 89.2 & 0.396 & 0.841 & 98.5 & 77.8 \\
    Codex alone & \textbf{99.4} & 86.8 & 0.648 & 1.311 & \textbf{99.5} & 71.2 \\
    \textbf{Fusion + full rev.} & \textbf{99.4} & \textbf{90.1} & 0.501 & 0.948 & 98.7 & \textbf{79.4} \\
    \midrule
    \multicolumn{7}{@{}l}{\emph{Unfiltered raw test set (all 763 labels, before excluding 57 GT defects)}} \\
    Soccer4D & 79.2 & 14.5 & 3.436 & 6.481 & --- & --- \\
    \fitg{} (arcs+rolls) & 41.9 & 32.5 & 1.313 & 6.437 & --- & --- \\
    Codex alone & \textbf{99.1} & 80.3 & 1.128 & 3.987 & --- & --- \\
    \textbf{Fusion + full rev.} & \textbf{99.1} & \textbf{83.4} & \textbf{0.979} & \textbf{1.505} & --- & --- \\
    \bottomrule
  \end{tabular*}
  \caption{\textbf{ISSIA-Soccer ablation, height split, and unfiltered audit.}
  Mean and P90 (m) use each method's predicted frames (\tabref{tab:ball3d} gives the 265-label common intersection).}
  \label{tab:supp_issia}
\end{table}

\tabref{tab:supp_issia} dissects our ISSIA-Soccer pipeline (\tabref{tab:ball3d}).
Raw back-projection yields only $13.7\%$ R@1\,m due to ray-depth amplification, while \fitg{} is accurate ($0.348$\,m) on just $38.4\%$ of labels.
Global fusion bridges active play ($92.5\%$ cov., $72.1\%$ R@1\,m); clip review removes distractors (spare balls, boots, flags) to reach $89.2\%$ ($0.396$\,m mean); filling the 24 out-of-clip frames hits $99.4\%$ cov.\ and $90.1\%$ R@1\,m ($88.5\%$ \texttt{cam1}, $91.7\%$ \texttt{cam2}), led by $+8.2$\,pt over Codex alone on airborne balls (\figref{fig:supp_issia_ball}c: $79.4\%$ vs.\ $71.2\%$; P90 $1.271$ vs.\ $2.662$\,m).

\paragraph{Audit of the 57 excluded labels.}
We uniformly excluded 57 of 763 raw ISSIA-3D labels for cross-view defects: 6 frames (\texttt{cam1}/\texttt{cam2} 1598--1600) where \texttt{cam2} GT froze mid-flight, and 51 frames (\texttt{cam1} 1792--1842) with multi-meter jumps at camera-pair switches.
Fusion + review still leads every baseline on all 763 unfiltered labels ($83.4\%$ vs.\ $80.3\%$ R@1\,m; $1.505$ vs.\ $3.987$\,m P90).

\end{document}